\documentclass{article}

\usepackage{arxiv}

\usepackage[utf8]{inputenc}
\usepackage[T1]{fontenc}
\usepackage{hyperref}
\usepackage{url}
\usepackage{booktabs}
\usepackage{amsfonts}
\usepackage{nicefrac}
\usepackage[expansion=false]{microtype}
\usepackage{graphicx}
\usepackage{float}
\usepackage{amsmath,amssymb,amsthm}
\usepackage{multirow}
\usepackage{array}
\usepackage{xcolor}
\usepackage{caption}
\usepackage{enumitem}
\usepackage{subcaption}
\usepackage{cleveref}
\usepackage{setspace}
\usepackage{natbib}
\usepackage{doi}
\usepackage{placeins}
\usepackage{adjustbox}
\usepackage{pifont}
\usepackage{tabularx}
\usepackage{makecell}
\usepackage{ragged2e}
\usepackage{xspace}
\usepackage{bm}

\usepackage{siunitx}
\usepackage{tikz}
\usetikzlibrary{arrows.meta,positioning,fit,backgrounds,calc}

\title{Touch Before You Harvest: A Simulator for Tactile Ripeness Grading in Robotic Tomato Harvesting}

\author{
  Rajmeet~Singh$^{*}$ \\
  Mohamed bin Zayed University of Artificial Intelligence\\
  Abu Dhabi, UAE \\
  \texttt{rajmeet.bhourji@mbzuai.ac.ae}
  \And
  Manveen~Kaur \\
  Department of Mechanical Engineering\\
  University of Windsor\\
  Windsor, ON N9B 3P4, Canada \\
  \texttt{Kaur79@uwindsor.ca}
  \And
  Appaso~Gadade \\
  Thapar Institute of Engineering and Technology\\
  Patiala, India \\
  \texttt{appaso.gadade@thapar.edu}
  \And
  Shahpour~Alirezaee \\
  Department of Mechanical Engineering\\
  University of Windsor\\
  Windsor, ON N9B 3P4, Canada \\
  \texttt{s.alirezaee@uwindsor.ca}
  \And
  \vspace{-1em}
  \normalsize\textit{$^{*}$ Corresponding author.}
}

\hypersetup{
  pdftitle={Touch Before You Harvest: A Simulator for Tactile Ripeness Grading in Robotic Tomato Harvesting},
  pdfsubject={Agricultural Robotics, Tactile Sensing, Simulation, Robotic Harvesting},
  pdfauthor={Rajmeet Singh, Manveen Kaur, Appaso Gadade, Shahpour Alirezaee},
  pdfkeywords={Agricultural robotics, Tactile sensing, Robotic manipulation, Simulation, Fruit ripeness estimation, Soft grippers, Harvesting robots},
  colorlinks=true,
  citecolor=blue,
  linkcolor=blue,
  urlcolor=blue
}

\begin{document}
\maketitle

% ── Abstract ──────────────────────────────────────────────────────────────────
\begin{abstract}
Tomato harvesting robots judge ripeness from colour, which fails at night and cannot detect overripe fruit. Firmness, the quantity that growers and postharvest standards actually use, can only be measured by touching the fruit. This paper presents a browser-based harvesting simulator in which a Franka arm on a mobile base squeeze-tests every tomato with compliant Fin Ray fingers carrying an elongated vision-based tactile skin. Gel images are rendered from a two-body Hertz contact between gel and fruit, so that fruit firmness shapes the tactile signal. A Hertz fit of force against finger closure with gel-compliance compensation recovers the fruit modulus in physical units without training labels, and the modulus is mapped to the six USDA ripeness stages plus an overripe class; only stages 4--6 are cut. Pendulous fruit swing on their pedicels under position-based dynamics, so the hand pushes neighbouring fruit aside instead of penetrating them. Over 20 simulated layouts (855 tomatoes), the squeeze test estimated the modulus with 3.1\% mean absolute error, cut no unripe or overripe fruit (against 45.1\% wrong cuts without it), raised ripe-fruit throughput from 44.2 to 55.6 per hour, and was unaffected by darkness, where colour accuracy fell to 59.5\%. Comparisons with re-implemented method families, ablations and Monte-Carlo sensitivity studies identify the encoder zero offset and within-stage firmness variability as the dominant limits to expect on hardware. All results are obtained in simulation.
\end{abstract}


\section{Introduction}\label{sec:intro}

Selective harvesting of greenhouse tomatoes remains labour-intensive because ripe fruit must be identified and picked individually \citep{kootstra2021selective,rajendran2024towards}. Harvesting robots rely on RGB or RGB-D perception to detect fruit and judge ripeness from colour \citep{arad2020sweeper,yolo26ripeloc2026}. Colour is an indirect and fragile proxy. At night or under supplementary lamps the image loses chromatic information, a camera can be occluded, and colour cannot distinguish a firm red tomato from an overripe, soft one. Firmness, the quantity growers and postharvest standards actually care about, falls steadily as tomatoes ripen \citep{kader1978firmness,li2015multiscale}. It can be measured only by touching the fruit.

Vision-based tactile sensors such as GelSight \citep{yuan2017gelsight} and DIGIT \citep{lambeta2020digit} image the deformation of a soft gel at sub-millimetre resolution, and they have been integrated into compliant Fin Ray fingers \citep{liu2022gelsightfinray,crooks2016finray}. Robotic firmness tests have assessed mango ripeness on the bench \citep{scimeca2019mango,blanes2016mango}. However, no existing tool lets a harvesting pipeline be developed and evaluated \emph{end-to-end} with touch in the loop: mobile navigation, approach among clustered fruit, squeeze test, decision, cut and placement, under realistic lighting. Agricultural simulators model the scene and robot \citep{deng2024gazeboplants,agriframe2025} but not tactile sensing. Tactile simulators \citep{wang2022tacto,si2022taxim} model the sensor but not the crop or the harvesting task.

This paper closes that gap with a simulation-first study. Its novelty is not a new contact or rendering model in isolation, but a harvesting simulator in which fruit firmness, rather than shape alone, shapes the tactile signal and drives every cut (Section~\ref{sec:novelty}). Building a tactile Fin Ray gripper and collecting labelled greenhouse data are the next steps of our hardware programme \citep{bhourji2026picking}, so we first ask what the sensing must deliver and how it interacts with colour vision and the harvest cycle.

\subsection{Contributions}
Our contributions are centred on simulator development:
\begin{enumerate}[leftmargin=*]
\item \textbf{A browser-based harvesting simulator with tactile fingers.} A Franka arm on a Husky A200 or Omron LD-90 base harvests a high-wire tomato greenhouse. The compliant Fin Ray fingers carry an elongated tactile skin over their tip halves, and a RealSense D435i wrist camera provides RGB and depth. It runs in a single web page with no installation and no dedicated GPU (Section~\ref{sec:sim}).
\item \textbf{A lightweight model of a vision-based tactile sensor for fruit.} A two-body Hertz contact between gel and fruit sets the imprint size and gel depth, a procedural skin texture is added, and RGB photometric shading and marker shear produce DIGIT- and GelSight-type images at about 3\,ms per finger frame (Section~\ref{sec:tactile}).
\item \textbf{A squeeze-test estimator and USDA-stage decision rule.} A force-controlled ramp, a Hertz fit of force against finger closure and removal of the calibrated gel compliance give the fruit modulus. The modulus is mapped to the six USDA colour stages \citep{usda1991tomato} plus an overripe class, and only stages 4--6 are cut (Section~\ref{sec:grading}). We compare it with four method families from the literature under identical simulated conditions and ablate its components (Section~\ref{sec:sota}).
\item \textbf{Contact dynamics for pendulous fruit and benchmark cases.} Tomatoes swing on their pedicels about the rachis joint under position-based dynamics \citep{muller2006pbd}, so the hand pushes neighbours aside instead of penetrating them. Scripted cases (standard, unripe test, night without wrist light, USDA day and night) with a touch on/off switch allow controlled comparisons (Section~\ref{sec:exp}).
\end{enumerate}

The remainder of the paper is organised as follows. Section~\ref{sec:related} reviews related work and states the novelty of this study. Section~\ref{sec:sim} describes the simulator, and Section~\ref{sec:tactile} the tactile sensing model and ripeness grading. Section~\ref{sec:exp} reports the experiments and results, Section~\ref{sec:discussion} discusses limitations, and Section~\ref{sec:conclusion} concludes.

% ===========================================================================
\section{Related Work}\label{sec:related}

\subsection{Harvesting Robots and Agricultural Simulation}
Reviews of selective harvesting identify variation, incomplete information and safety as the core challenges \citep{kootstra2021selective,rajendran2024towards}. Field systems such as SWEEPER report cycle times of tens of seconds with perception based on RGB-D cameras \citep{arad2020sweeper}. Simulation is increasingly used for greenhouse development: Gazebo plug-ins model plant motion with Cosserat rods \citep{deng2024gazeboplants}, and digital twins of greenhouse rovers support remote operation \citep{singh2024deep,agriframe2025}. Our own prior work validated a tomato picking pipeline in Isaac Sim before deployment \citep{bhourji2026picking}. None of these model tactile sensing on the end-effector for tomato harvesting.

\subsection{Vision-Based Tactile Sensors and Their Simulation}
GelSight measures contact geometry with a coated elastomer and photometric stereo \citep{yuan2017gelsight}. DIGIT miniaturises the concept for robot fingers \citep{lambeta2020digit}, and GelSight Fin Ray embeds an elongated sensing region in a compliant finger \citep{liu2022gelsightfinray}. TACTO renders vision-based tactile images at high rate with a physics engine \citep{wang2022tacto}, and Taxim uses an example-based optical model with marker motion \citep{si2022taxim}. These simulators target generic rigid objects. We instead couple a deliberately lightweight optical model to a fruit contact model whose compliance carries the quantity of interest.

\subsection{Ripeness from Touch}
Firmness decreases monotonically during tomato ripening \citep{kader1978firmness,li2015multiscale}. Robotic grippers have estimated mango ripeness from stiffness measured with capacitive arrays or accelerometers \citep{scimeca2019mango,blanes2016mango}. Table~\ref{tab:simcmp} summarises how the closest simulators compare.

\begin{table}[!ht]
\caption{Capabilities of related simulators (\checkmark: supported; $\circ$: partial or not reported; --: not supported).}
\label{tab:simcmp}
\centering
\setlength{\tabcolsep}{3pt}
\begin{adjustbox}{max width=\linewidth}
\begin{tabular}{@{}lccccccc@{}}
\toprule
\textbf{Simulator} & \rotatebox{70}{\textbf{Crop scene}} & \rotatebox{70}{\textbf{Harvest cycle}} & \rotatebox{70}{\textbf{Tactile images}} & \rotatebox{70}{\textbf{Fruit compliance}} & \rotatebox{70}{\textbf{Fruit contact dyn.}} & \rotatebox{70}{\textbf{Ripeness grading}} & \rotatebox{70}{\textbf{Runs in browser}}\\
\midrule
TACTO \citep{wang2022tacto} & -- & -- & \checkmark & -- & \checkmark & -- & --\\
Taxim \citep{si2022taxim} & -- & -- & \checkmark & -- & -- & -- & --\\
Gazebo Plants \citep{deng2024gazeboplants} & \checkmark & $\circ$ & -- & -- & \checkmark & -- & --\\
agriFrame \citep{agriframe2025} & \checkmark & $\circ$ & -- & -- & $\circ$ & -- & --\\
\textbf{AgriBot (ours)} & \checkmark & \checkmark & \checkmark & \checkmark & \checkmark & \checkmark & \checkmark\\
\bottomrule
\end{tabular}
\end{adjustbox}
\end{table}

\subsection{Novelty of This Work}\label{sec:novelty}
The individual building blocks (Hertz contact, photometric tactile rendering, position-based dynamics) are established; the novelty lies in how they are combined and in what the combination makes measurable:
\begin{itemize}[leftmargin=*]
\item \emph{Touch inside the harvest cycle.} To our knowledge, this is the first harvesting simulator in which a tactile gripper grades every fruit within the complete cycle of navigation, approach among clustered fruit, squeeze, decision, cut and placement. Agricultural simulators omit touch, and tactile simulators omit the crop and the task (Table~\ref{tab:simcmp}).
\item \emph{Compliance-aware tactile rendering.} Unlike TACTO and Taxim, which assume rigid objects, the gel and the fruit are modelled as compliances in series, so the size and depth of the imprint depend on fruit firmness. Ripeness thus becomes observable in the simulated tactile signal.
\item \emph{Label-free grading in physical units.} A Hertz fit with gel compensation returns the fruit modulus in kPa and maps it to USDA stages plus an overripe class without any training labels. Previous robotic firmness tests returned unitless features, required per-sensor calibration on labelled fruit and were evaluated on the bench rather than during harvesting \citep{scimeca2019mango,blanes2016mango}.
\item \emph{Rejection of overripe fruit and independence from light.} Colour proposes and touch decides, so overripe fruit, which colour accepts as red, are left on the plant and decisions are unchanged at night.
\item \emph{Design guidance before hardware.} The simulator identifies the encoder zero offset as the dominant sensor error, within-stage firmness variability as the main real-world limit, and the cost of touch as about 4.5\% of the cycle. These findings specify the tactile finger that will be built next.
\end{itemize}

% ===========================================================================
\section{Simulator}\label{sec:sim}

\subsection{Scene, Robots and Harvest Planner}
\begin{figure}[!ht]
\centering
\begin{subfigure}[t]{0.85\linewidth}
\centering\includegraphics[width=\linewidth]{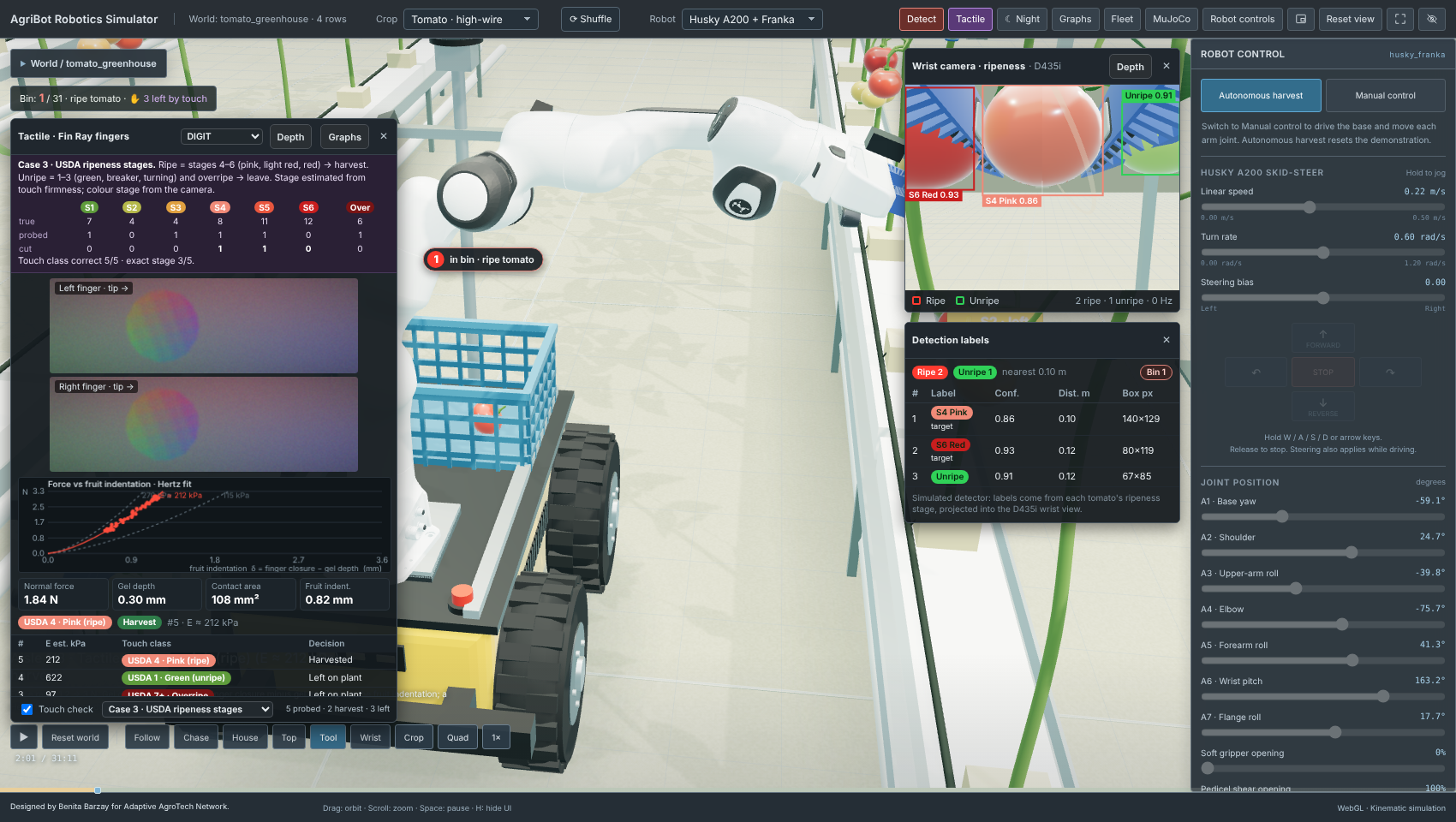}
\caption{Case~1 (day): wrist camera labels the USDA colour stage, touch confirms it.}
\end{subfigure}\hfill
\begin{subfigure}[t]{0.85\linewidth}
\centering\includegraphics[width=\linewidth]{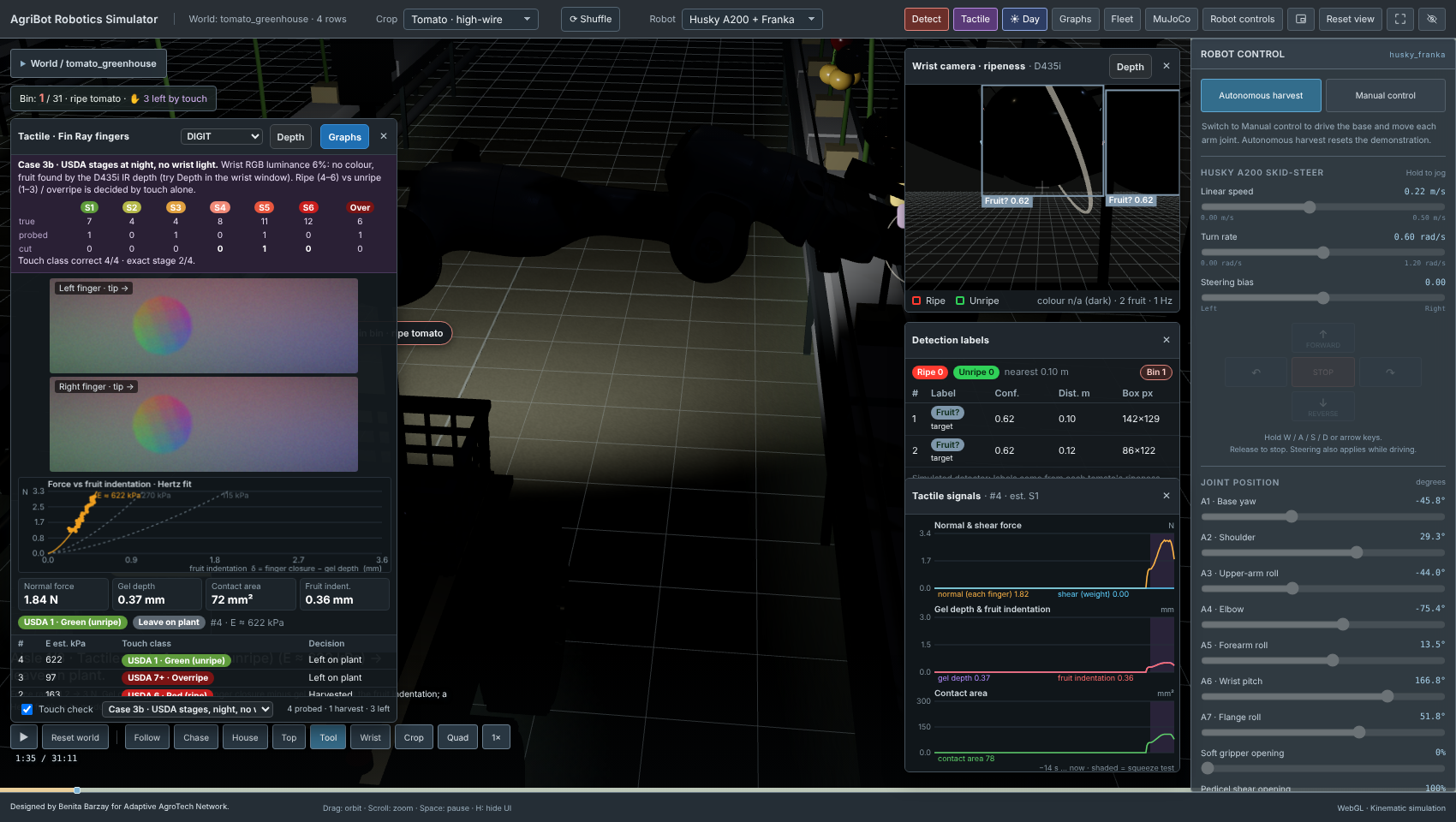}
\caption{Case~2 (night, no wrist light): colour is lost, touch decides alone.}
\end{subfigure}
\caption{The AgriBot simulator during a squeeze test. The tactile window (left) shows the imprints on both fingers, the force--indentation fit and the USDA stage tally. The wrist window (top right) shows the D435i view with detections, and the signal window (b, right) plots force, gel depth and contact area over time.}
\label{fig:teaser}
\end{figure}

The AgriBot simulator (Fig.~\ref{fig:teaser}) is written in JavaScript on three.js and runs in a single web page (about 5.8\,MB, no plug-ins). The greenhouse contains four rows of high-wire tomato plants with trusses of 2--4 target fruit and further fruit hanging close to them. Each target is assigned a USDA stage (Section~\ref{sec:grading}), and fruit layouts are randomised by a seed. The robot is a 7-DoF Franka arm on a Clearpath Husky A200 or an Omron LD-90. A planner produces 45\,Hz trajectories for aisle navigation, truss detection, approach, grasp, squeeze test, cut, transport and crate placement, using Cartesian interpolation with joint-space fallbacks. The same scene supports cucumbers, deleafing and multi-robot fleets; this paper uses the tomato harvesting task.

\subsection{Fin Ray Fingers with an Elongated Tactile Skin}
Each soft Fin Ray finger (TPU, 123\,mm long) carries a gel strip over its tip half (Fig.~\ref{fig:sensor}a). The strip is 52\,mm long and 16\,mm wide (DIGIT-type) or 50$\times$14.3\,mm (GelSight-type), with the camera and LEDs in the hollow between the ribs, following the GelSight Fin Ray layout \citep{liu2022gelsightfinray}. The grasp centre was placed 138.4\,mm from the hand frame so that the fruit equator lies on the strip (finger coordinate $z=80$\,mm).

\subsection{Pendulous Fruit and Contact Dynamics}\label{sec:pbd}
\begin{figure}[!ht]
\centering
\begin{subfigure}[t]{0.5\linewidth}
\centering\includegraphics[width=\linewidth,trim=250 60 250 60,clip]{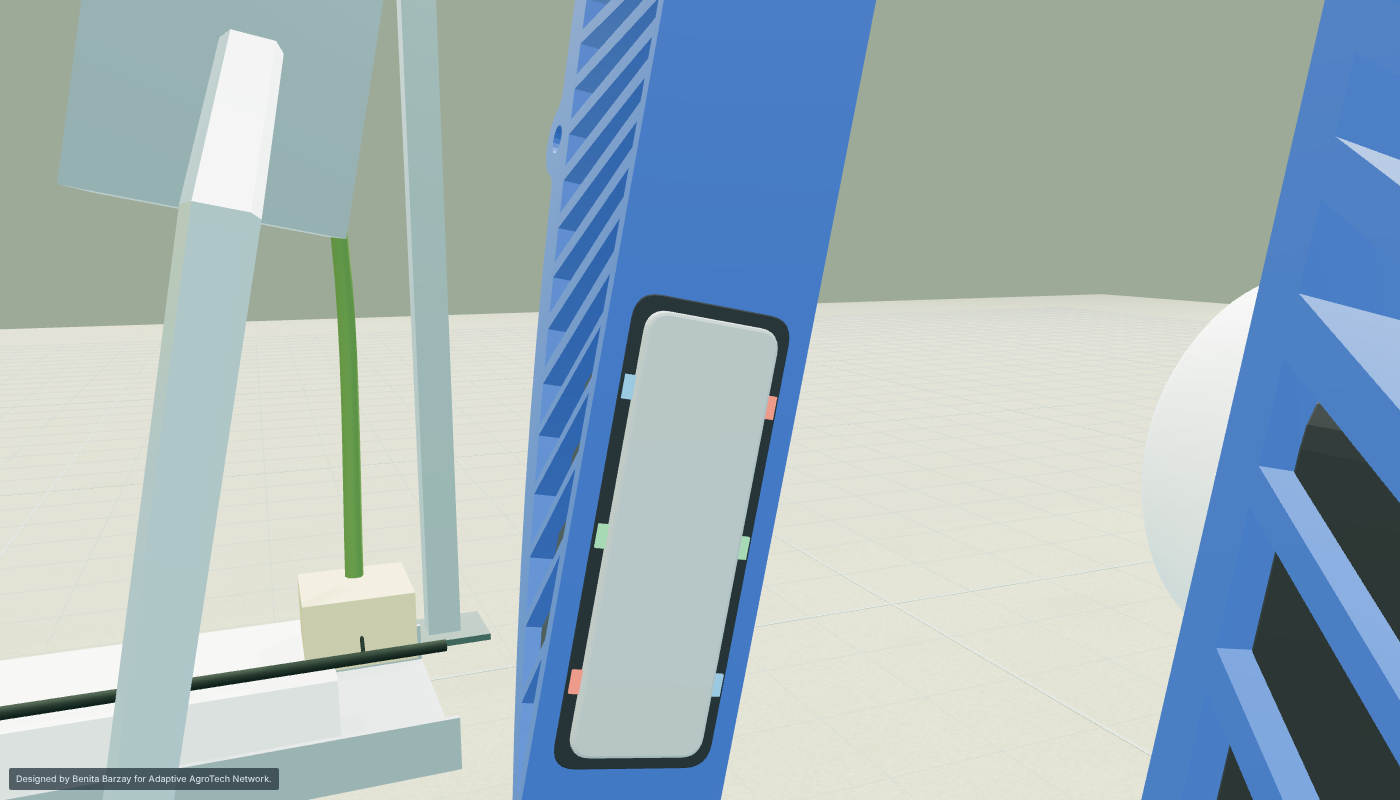}
\caption{Tactile strip on the Fin Ray tip half.}
\end{subfigure}\hfill
\begin{subfigure}[t]{0.5\linewidth}
\centering\includegraphics[width=\linewidth,trim=0 0 150 0,clip]{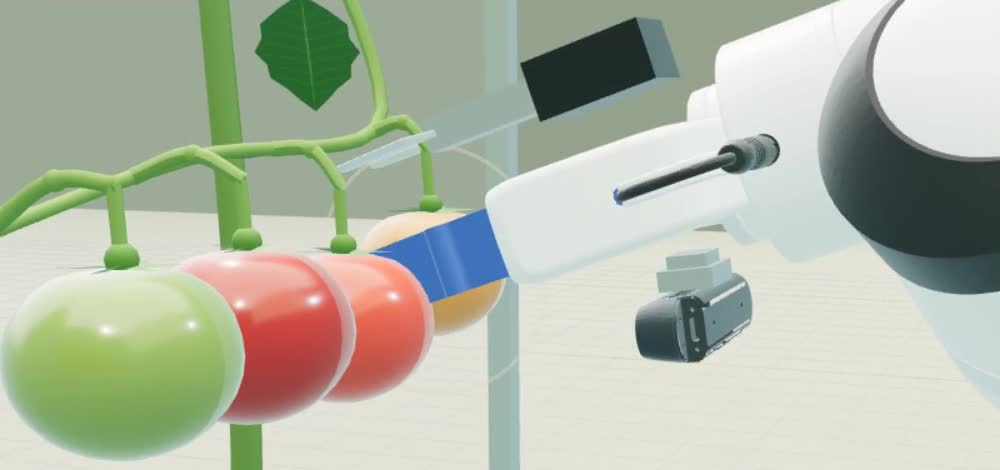}
\caption{Neighbours pushed aside, still attached.}
\end{subfigure}
\caption{(a) Elongated gel skin with its LED frame on the contact face of the Fin Ray finger. (b) While a turning tomato is squeeze-tested, the fingers push the neighbouring fruit, which swing about their pedicels instead of being penetrated.}
\label{fig:sensor}
\end{figure}

Every target and every tomato within 20\,cm of one is a dynamic body. Fruit and pedicel swing rigidly about the rachis joint $\mathbf{p}_j$ as a damped pendulum of length $L=\lVert\mathbf{x}_0-\mathbf{p}_j\rVert$. We integrate with position-based dynamics \citep{muller2006pbd} at 240\,Hz substeps. Each substep predicts the position, projects it onto the sphere $\lVert\mathbf{x}-\mathbf{p}_j\rVert=L$, then resolves penetration against the kinematic colliders (wedge-shaped finger prisms including the gel, the hand and the pedicel shear) and fruit--fruit contacts in three iterations. Velocities are recovered from positions and damped. The fruit is rendered with the same rotation as its pedicel, so it remains attached to the plant until it is cut (Fig.~\ref{fig:sensor}b).

\subsection{Wrist Camera and Lighting Cases}
A RealSense D435i on the wrist provides RGB (62$^\circ$ field of view) and a turbo-coloured depth view. In daylight it labels each fruit's USDA colour stage. Case~1 and Case~2 switch to night with the wrist ring light off. The greenhouse lamps are dark and the wrist image falls to about 4\% mean luminance, so fruit are detected only from IR depth, while the tactile skin, which has its own LEDs, is unaffected. Case~1 places colour-ambiguous turning fruit first in the route, and Cases~1 and~2 sample all USDA stages.

% ===========================================================================
\section{Tactile Sensing and Ripeness Grading}\label{sec:tactile}

\subsection{Two-Body Contact Model}
\begin{figure}[!ht]
\centering
\includegraphics[width=1.0\linewidth]{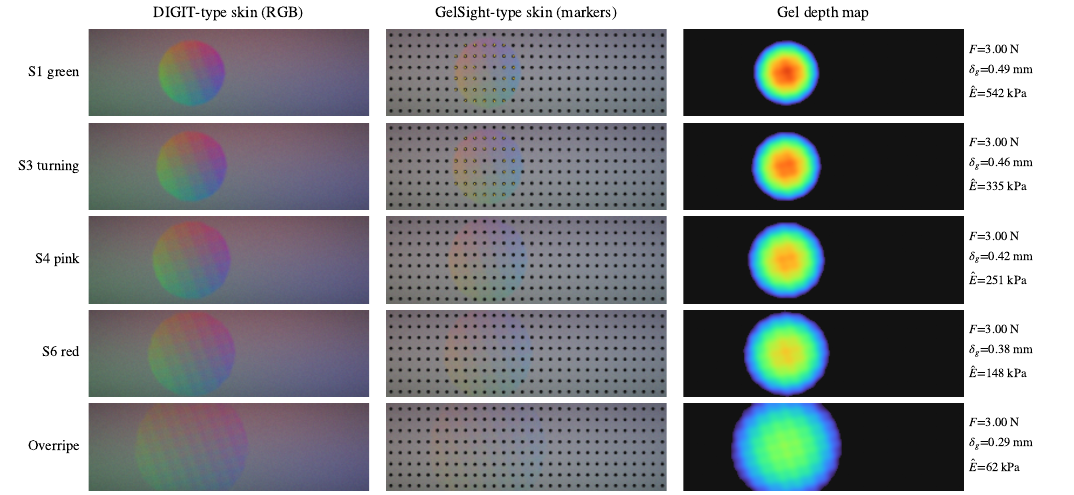}
\caption{Simulated tactile images of the left finger at the peak of the squeeze (3\,N) for five ripeness stages. Left: DIGIT-type RGB gel. Centre: GelSight-type gel with markers (arrows: displacement $\times$3). Right: reconstructed gel depth. Softer fruit gives a larger, shallower imprint: from S1 to overripe the contact area grows from 110 to 281\,mm$^2$ and the gel depth falls from 0.49 to 0.29\,mm. The fitted modulus is listed at right.}
\label{fig:tactgrid}
\end{figure}

Gel and fruit are elastic half-spaces in series. With $E^*=E/(1-\nu^2)$ and $\nu=0.45$ for both, the combined modulus and the Hertz law for an effective radius $R_e$ are
\begin{equation}
\frac{1}{E_c^*}=\frac{1}{E_g^*}+\frac{1}{E_f^*},\qquad F=\tfrac{4}{3}E_c^*\sqrt{R_e}\,\delta^{3/2},\label{eq:hertz}
\end{equation}
where $\delta$ is the total approach (finger closure from first contact)~\citep{johnson1985contact}. The approach is shared as $\delta_g=\delta E_c^*/E_g^*$ (gel) and $\delta_f=\delta E_c^*/E_f^*$ (fruit), and the contact radius is $a=\sqrt{R_e\delta}$. For a tomato $R_e=R$. For an elongated fruit we use $R_e=\sqrt{R_1R_2}$ with an elliptical patch. The gel moduli are $E_g=0.6$\,MPa (DIGIT-type) and 0.8\,MPa (GelSight-type). A softer fruit therefore produces a \emph{larger but shallower} imprint at the same force (Fig.~\ref{fig:tactgrid}). At the 3\,N peak of the squeeze test (Section~\ref{sec:grading}) the fruit indentation is 0.5--1.8\,mm for S1--S6 ($\le$5.5\% of a 32\,mm radius) and the contact radius $a/R=0.18$--$0.26$, inside the usual small-strain range of Hertz theory; only the softest overripe fruit approaches $a/R\approx0.33$. The mean contact pressure stays below 50\,kPa, and 3\,N is below the 4.5--9.2\,N exocarp rupture forces reported for tomatoes across ripening stages \citep{zheng2023mechanical}, so the test is intended to be non-destructive.

\subsection{Tactile Image Formation}
The gel is sampled on a $240\times74$ grid ($\approx$0.22\,mm pixels). Inside the patch the gel surface conforms to the deformed fruit:
\begin{equation}
h(s,t)=\max\!\Big(0,\;\delta_g-\frac{t^2}{2R_1'}-\frac{s^2}{2R_2'}+\tau(s,t)\Big),\quad R_i'=\frac{R_i\,\delta}{2\delta_g},
\end{equation}
so that $h$ vanishes at the Hertz radius. Here $s,t$ are coordinates along and across the fruit axis projected onto the pad, and $\tau$ is a procedural skin texture (smooth for tomato, warts and ribs for cucumber). After a 3$\times$3 elastomer low-pass, normals $\mathbf{n}=(-\partial_x h,-\partial_y h,1)/\lVert\cdot\rVert$ are shaded with three coloured LEDs at 28$^\circ$ elevation (DIGIT-type) or four lights (GelSight-type):
\begin{equation}
I_c(\mathbf{p})=v(\mathbf{p})\big[B_c(\mathbf{p})+\kappa\textstyle\sum_\ell \rho_{\ell c}\,(\mathbf{n}\cdot\mathbf{l}_\ell-\mathbf{n}_0\cdot\mathbf{l}_\ell)\big]+\eta_c(\mathbf{p}),
\end{equation}
with a background gradient $B_c$, vignetting $v$ and fixed-pattern noise $\eta_c$. The GelSight-type gel carries a 30$\times$8 marker grid. Markers are displaced by the shear from fruit weight while it is held, projected into the pad plane with a gel compliance of 0.35\,mm/N, and by the radial bulge of the imprint, each weighted by proximity to contact.

\subsection{Squeeze Test and Modulus Estimation}\label{sec:grading}
After the fingers close on a target (hold force $F_h=1.2$\,N), the gripper ramps to $F_m=3.0$\,N in 0.9\,s, holds and relaxes, for 1.6\,s in total. Along the loading ramp $K=41$ samples are recorded. The normal force comes from the calibrated gel depth (1.2\% noise), and the finger closure from the encoder (0.018\,mm noise plus a per-probe zero offset of 0.02\,mm s.d.). The radius $\hat R_e$ is estimated from the finger opening at contact (2\% s.d.). Writing $c_k$ for the measured closure, the least-squares Hertz fit and the gel compensation are
\begin{equation}
\hat K=\frac{\sum_k F_k c_k^{3/2}}{\sum_k c_k^{3}},\quad \hat E_c^*=\frac{3\hat K}{4\sqrt{\hat R_e}},\quad \hat E_f^*=\Big(\frac{1}{\hat E_c^*}-\frac{1}{E_g^*}\Big)^{-1}.
\end{equation}
The fruit indentation shown in the interface is $c_k$ minus the reconstructed gel depth. The compensation assumes a calibrated $E_g$. A noise-free analysis of Eq.~(\ref{eq:hertz}) shows that a $\pm$10\% error in $E_g$ causes no class change for any band, and a $+$20\% error none either. Only a $-$20\% error (gel assumed too soft) biases stiff fruit upward enough to classify the stiffest 16\% of S4 fruit as unripe (DIGIT-type; 2\% for the stiffer GelSight-type gel). This error leaves ripe fruit on the plant but never causes a wrong cut.

\subsection{USDA Stages and Decision}
\begin{figure}[!ht]
\centering
\begin{adjustbox}{width=0.75\linewidth}
\begin{tikzpicture}[node distance=2.5mm and 2.5mm,
  box/.style={draw,rounded corners=2pt,align=center,font=\scriptsize,minimum height=7mm,inner sep=2pt,fill=white},
  vis/.style={box,fill=orange!12},tac/.style={box,fill=violet!10},dec/.style={box,fill=green!12},
  arr/.style={-{Stealth[length=1.6mm]},semithick}]
\node[vis,text width=15mm](cam){Wrist D435i\\RGB + IR depth};
\node[vis,text width=14mm,right=of cam](det){Detect \&\\localise fruit};
\node[box,text width=13mm,right=of det](app){Approach,\\close Fin Ray};
\node[tac,text width=14mm,right=of app](sq){Squeeze ramp\\1.2$\to$3.0\,N};
\node[tac,text width=15mm,below=5mm of sq](img){Gel images\\(L/R fingers)};
\node[tac,text width=14mm,left=of img](fit){Hertz fit,\\gel removed $\to\hat E_f$};
\node[dec,text width=13mm,left=of fit](stage){USDA stage\\S1--S6, Over};
\node[dec,text width=15mm,left=of stage](cut){S4--S6: cut\\else: leave};

\draw[arr](cam)--(det);\draw[arr](det)--(app);\draw[arr](app)--(sq);\draw[arr](sq)--(img);\draw[arr](img)--(fit);\draw[arr](fit)--(stage);\draw[arr](stage)--(cut);
\draw[arr,dashed,orange!70!black](det.south)--node[right,font=\tiny,align=left,text=orange!60!black]{colour stage\\(day only)}(stage.north);
\end{tikzpicture}
\end{adjustbox}
\caption{Sensing and decision pipeline. Colour is optional and only displayed or fused in daylight. The squeeze test and the touch-derived USDA stage decide every cut.}
\label{fig:pipeline}
\end{figure}
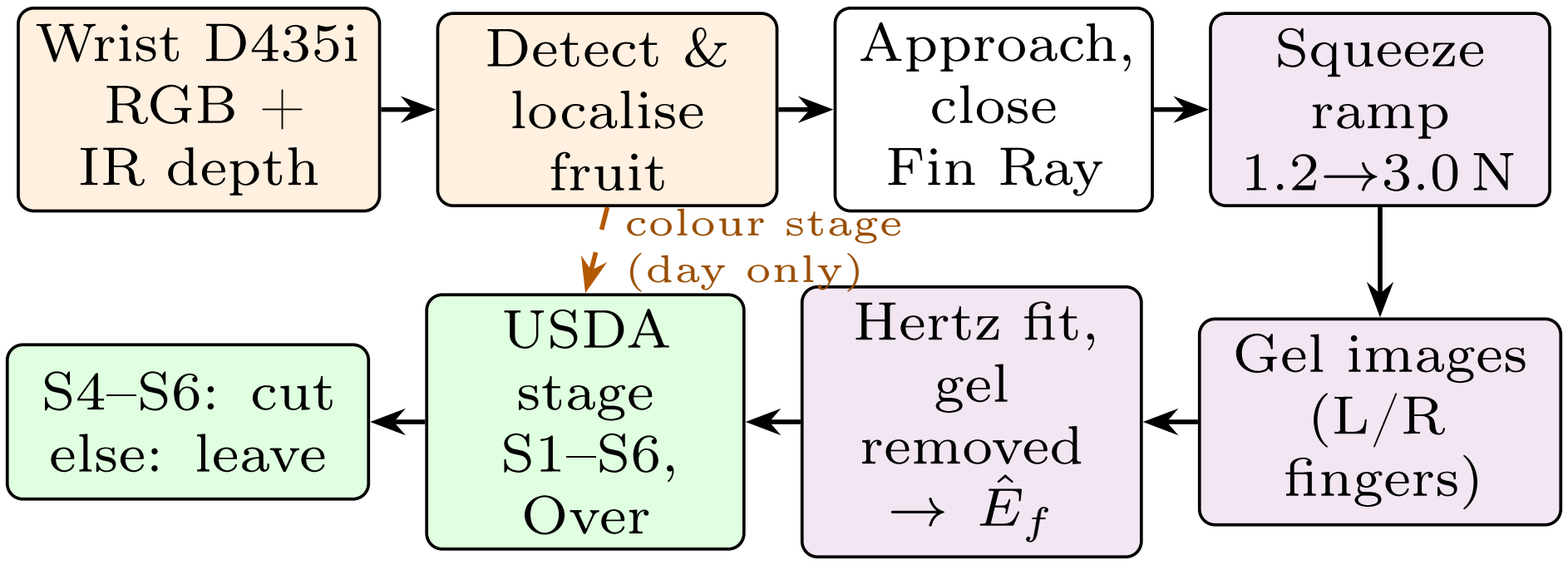

USDA colour classes \citep{usda1991tomato} range from green (S1) through breaker, turning, pink and light red to red (S6, $>$90\% red surface). We add an overripe class (soft fruit past S6). Each simulated tomato receives a stage, the matching surface colour and a modulus drawn uniformly from a stage band (Table~\ref{tab:usda}). The bands decrease monotonically, as reported for ripening tomatoes \citep{kader1978firmness,li2015multiscale}, and span about one order of magnitude from S1 to overripe, comparable to the roughly tenfold firmness range measured across ripening. The ripe/overripe boundary is of the same order (10$^2$\,kPa) as the modulus implied by the minimum marketable firmness of 1.28--1.45\,N\,mm$^{-1}$~\citep{batu2004firmness} under Eq.~(\ref{eq:hertz}), although the exact conversion depends on the test geometry. The absolute values are therefore literature-anchored but synthetic, and the simulator exposes them as parameters to be recalibrated per cultivar. The estimate $\hat E_f$ is mapped to a stage by the midpoints of the gaps between adjacent bands (e.g.\ 270\,kPa between S3 and S4, 115\,kPa between S6 and overripe), which maximises the margin to both neighbouring stages. Fig.~\ref{fig:pipeline} depicts the sensing and decision pipeline. Fruit is cut only if the touch stage is S4--S6; otherwise the fingers open and the tomato stays on the plant. In daylight the wrist camera's colour stage is displayed alongside for comparison and fusion (Section~\ref{sec:vision}).

\begin{table}[!ht]
\caption{USDA stages and simulated fruit modulus bands.}
\label{tab:usda}
\centering
\setlength{\tabcolsep}{4pt}
\begin{adjustbox}{max width=\linewidth}
\begin{tabular}{@{}llcl@{}}
\toprule
\textbf{Stage} & \textbf{USDA colour definition} & \textbf{$E_f$ band (kPa)} & \textbf{Action}\\
\midrule
S1 Green & surface completely green & 480--700 & leave\\
S2 Breaker & $\le$10\% non-green & 380--460 & leave\\
S3 Turning & 10--30\% coloured & 295--355 & leave\\
S4 Pink & 30--60\% pink/red & 205--250 & \textbf{cut}\\
S5 Light red & 60--90\% pinkish-red & 160--205 & \textbf{cut}\\
S6 Red & $>$90\% red & 125--165 & \textbf{cut}\\
Overripe & red, soft & 55--105 & leave\\
\bottomrule
\end{tabular}
\end{adjustbox}
\end{table}

% ===========================================================================
\section{Experiments and Results}\label{sec:exp}

\subsection{Experimental Setup}
All results are from simulation. Grading and harvest outcomes use 20 randomised layouts of the USDA case (seeds 1--20; 855 targets, 42.8$\pm$9.4 per layout). The stage counts are S1 98, S2 92, S3 105, S4 115, S5 156, S6 198 and overripe 91. Each layout is planned twice, with and without the squeeze test. Colour--touch comparisons use the wrist images of six layouts rendered under three lighting conditions. Contact dynamics are evaluated on three layouts over 600\,s each. Monte-Carlo sensitivity studies call the same estimator code with 3000--5000 draws per setting.

\subsection{Touch-Based Ripeness Grading}
\begin{figure}[!ht]
\centering\includegraphics[width=0.7\linewidth]{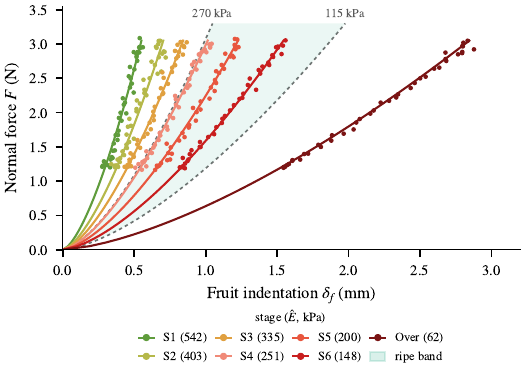}
\caption{Measured force versus fruit indentation during the loading ramp (dots) and Hertz fits (lines) for one tomato of each stage. The shaded region is the ripe band between the S3/S4 (270\,kPa) and S6/overripe (115\,kPa) boundaries.}
\label{fig:fd}
\end{figure}

\begin{figure}[!ht]
\centering\includegraphics[width=0.6\linewidth]{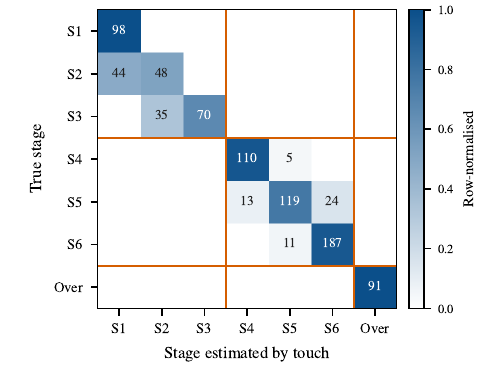}
\caption{USDA stage confusion of the squeeze test over 20 layouts (855 tomatoes). Orange lines separate the unripe (S1--S3), ripe (S4--S6) and overripe classes; no fruit crosses a class boundary.}
\label{fig:conf}
\end{figure}

Fig.~\ref{fig:fd} shows force--indentation samples and fits for one tomato of each stage. The three classes are well separated, and stages within a class differ by a few tenths of a millimetre. Across the 855 targets the modulus estimate had a mean absolute percentage error of 3.1\%. Every fruit was assigned the correct class (unripe, ripe or overripe; 95\% Wilson upper bound on the class error rate 0.45\%) and 84.6\% the exact USDA stage (95\% CI 82.0--86.8\%; Fig.~\ref{fig:conf}). Exact-stage errors occur only between adjacent stages within a class (e.g., S2$\leftrightarrow$S1, S5$\leftrightarrow$S4/S6), where the bands abut and the estimate error is comparable to the band width. These errors never change the harvest decision.

\subsection{Colour Versus Touch Under Lighting Changes}\label{sec:vision}
\begin{figure}[!ht]
\centering
\includegraphics[width=0.85\linewidth]{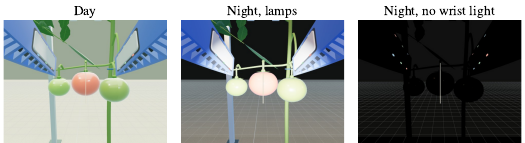}\\[1mm]
\includegraphics[width=0.85\linewidth]{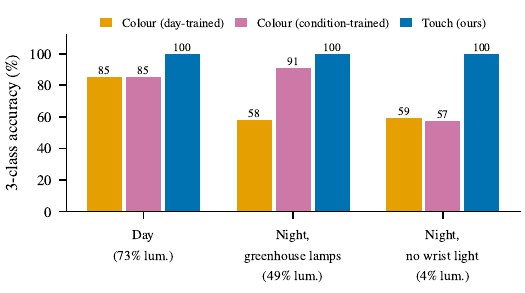}
\caption{Top: the same wrist view under the three lighting conditions. Bottom: 3-class ripeness accuracy (unripe/ripe/overripe) of a colour classifier trained on day images or on the test condition, and of the tactile squeeze test, on seeds 4--6 (148 fruit per condition).}
\label{fig:vision}
\end{figure}

As a colour baseline we render the wrist image at the start of each approach and take the mean chromaticity $(r,g)$ of the central 55\% of the projected fruit disc. A camera model adds shot and read noise and auto-exposure gain to the 8-bit render. Each fruit is then assigned to the nearest stage centroid, using centroids trained on day images (seeds 1--3) or on the same condition. Testing on seeds 4--6 (Fig.~\ref{fig:vision}):
\begin{itemize}[leftmargin=*]
\item \textbf{Day} (73\% mean luminance): colour reaches 85.1\% 3-class accuracy. Most errors are overripe fruit, which is red, classified as S6.
\item \textbf{Night under greenhouse lamps} (49\%): a day-trained classifier drops to 58.1\% because of the colour cast, and recovers to 91.2\% only when retrained for that condition.
\item \textbf{Night without wrist light} (4\%): accuracy is 59.5\%, or 57.4\% even when retrained.
\end{itemize}
Touch grading is independent of illumination and remains 100\%. Measured by harvest decisions, the day-trained colour classifier alone would have cut 4, 12 and 19 non-ripe fruit (precision 93.8\%, 72.1\% and 73.2\%) in the three conditions, against none for touch. Fusing them with an AND rule, cutting only if both colour and touch say ripe, did not improve precision over touch (both 100\%) but lowered day recall to 78.2\%. We therefore use colour to propose and display, and let touch decide.

\subsection{Comparison with Existing Approaches}\label{sec:sota}
\begin{figure}[!ht]
\centering\includegraphics[width=\linewidth]{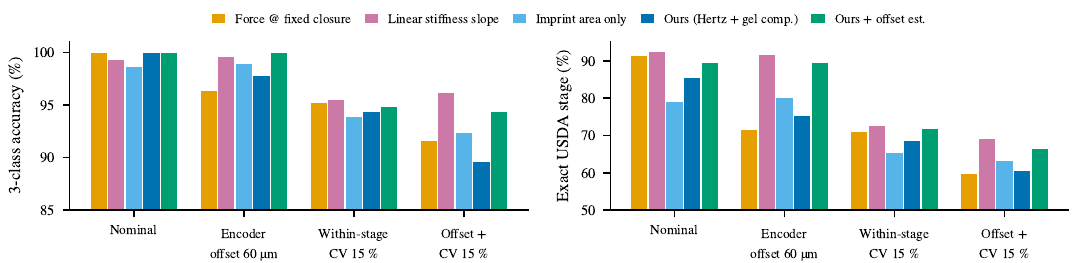}
\caption{Accuracy of the compared ripeness methods under nominal conditions and three perturbations (test seeds 11--20, 441 tomatoes). Left: unripe/ripe/overripe classes. Right: exact USDA stage.}
\label{fig:sota}
\end{figure}

Published firmness and tactile methods were evaluated on real fruit with different hardware, so their reported numbers are not directly comparable. We therefore re-implemented the \emph{principle} of each method family inside the simulator and fed all of them identical squeeze data. The data are generated by the same contact and noise model on the test layouts (seeds 11--20, 441 tomatoes); thresholds of the learned baselines are trained on seeds 1--10 (414 tomatoes). The families are:
\begin{enumerate}[label=(\roman*),leftmargin=*]
\item \emph{force at a fixed closure}, a position-controlled squeeze to 1.0\,mm as in gripper firmness tests \citep{blanes2016mango};
\item \emph{linear stiffness}, the slope of force against closure over the ramp, as in soft-haptic probing \citep{scimeca2019mango};
\item \emph{imprint area only}, where the Hertz modulus is computed from the contact radius measured in the tactile image at peak force, without the encoder \citep{yuan2017gelsight}.
\end{enumerate}
Families (i) and (ii) map their feature to a stage with class centroids learned in log space. Family (iii) and ours map the modulus with the physical bands of Table~\ref{tab:usda}. We test four conditions: nominal noise, a 60\,\textmu m encoder zero offset, 15\% within-stage biological variability, and both combined (Table~\ref{tab:sota}, Fig.~\ref{fig:sota}). The colour baseline of Section~\ref{sec:vision} is listed for reference.

\begin{table}[!ht]
\caption{Comparison with method families from the literature, re-implemented on identical simulated data (3-class accuracy / exact USDA stage accuracy, \%).}
\label{tab:sota}
\centering
\small
\setlength{\tabcolsep}{3pt}
\begin{tabularx}{\linewidth}{@{}>{\RaggedRight\arraybackslash}X l c c c c c c@{}}
\toprule
\textbf{Method family} & \textbf{Sensing} & \makecell{\textbf{Training}\\\textbf{labels}} & \makecell{\textbf{Physical}\\\textbf{$E$}} & \textbf{Nominal} & \makecell{\textbf{Encoder}\\\textbf{offset 60\,\textmu m}} & \makecell{\textbf{Within-stage}\\\textbf{CV 15\%}} & \makecell{\textbf{Offset}\\\textbf{+ CV}}\\
\midrule
Colour chromaticity$^\dagger$ \citep{arad2020sweeper,yolo26ripeloc2026} & RGB & yes & no & 85.1/73.6 & \multicolumn{3}{c}{59.5 at night, no light} \\
Force at fixed closure \citep{blanes2016mango} & encoder + F & yes & no & 100.0/91.2 & 96.4/71.4 & 95.2 & 91.6 \\
Linear stiffness slope \citep{scimeca2019mango} & encoder + F & yes & no & 99.3/92.3 & 99.5/91.6 & 95.5 & 96.1 \\
Imprint area only \citep{yuan2017gelsight} & tactile image & no & yes & 98.6/78.9 & 98.9/80.0 & 93.9 & 92.3 \\
\textbf{Ours} (Hertz fit + gel comp.) & tactile + enc. & no & yes & 100.0/85.5 & 97.7/75.3 & 94.3 & 89.6 \\
\textbf{Ours} + offset estimation & tactile + enc. & no & yes & 100.0/89.3 & 100.0/89.3 & 94.8 & 94.3 \\
\bottomrule
\end{tabularx}
\par\vspace{2pt}
{\footnotesize $^\dagger$Rendered wrist images, seeds 4--6, day-trained classifier (Section~\ref{sec:vision}). Learned baselines are trained on seeds 1--10; physical methods use only the stage bands in kPa and the calibrated gel modulus.}
\end{table}

All touch-based families clearly outperform colour. Under nominal conditions the learned baselines reach a slightly higher exact-stage accuracy (91--92\%) than our estimator (85.5\%), because their thresholds are fitted to the same distribution they are tested on. They require labelled fruit for every cultivar and sensor, however, and return only a unitless feature. Our estimator needs no training labels, returns the modulus with 2.9\% error and keeps 100\% class accuracy. The fixed-closure test is the most fragile: an encoder offset shifts its operating point, and its exact-stage accuracy falls to 71.4\%. The stiffness slope is offset-invariant by construction and remains robust (99.5\%). The imprint-area method avoids the encoder but is limited by pixel quantisation of the contact rim (7.0\% modulus error, 78.9\% exact stage). Our basic estimator is sensitive to the offset (75.3\% exact stage). Adding contact-offset estimation, i.e.\ fitting $F=K(c-c_0)^{3/2}$ with $c_0$ found by a 1-D search, restores 100\% class and 89.3\% stage accuracy, the best physical-unit result in every condition. Within-stage variability affects all methods similarly (class accuracy 93.9--95.5\%), confirming that it is a property of the fruit rather than of the sensing method.

\subsection{Ablation Study}
\textbf{Estimator components.} Table~\ref{tab:abl} removes one component of the estimator at a time.
\begin{itemize}[leftmargin=*]
\item \emph{Gel compliance compensation} is essential. Without it, the fitted modulus is the series value $E_c$, which underestimates stiff fruit, and class accuracy falls to 65.8\% with 106 wrong cuts.
\item \emph{Radius estimate.} Assuming a nominal 32\,mm radius keeps class accuracy but costs 7 points of exact-stage accuracy.
\item \emph{Single peak sample.} Fitting the ramp instead of one peak sample matters mainly under an encoder offset.
\item \emph{Contact-offset estimation} is the most valuable addition.
\end{itemize}

\begin{table}[!ht]
\caption{Estimator ablation on test seeds 11--20 (441 tomatoes).}
\label{tab:abl}
\centering
\setlength{\tabcolsep}{3pt}
\begin{adjustbox}{max width=\linewidth}
\begin{tabular}{@{}lcccccccc@{}}
\toprule
 & \multicolumn{4}{c}{\textbf{Nominal}} & \multicolumn{4}{c}{\textbf{Encoder offset 60\,\textmu m}}\\
\cmidrule(lr){2-5}\cmidrule(l){6-9}
\textbf{Variant} & \textbf{3-cl.} & \textbf{Stage} & \textbf{MAPE} & \textbf{FP} & \textbf{3-cl.} & \textbf{Stage} & \textbf{MAPE} & \textbf{FP}\\
\midrule
Full estimator (Ours) & 100.0 & 85.5 & 2.9 & 0 & 97.7 & 75.3 & 7.9 & 3 \\
$-$ gel compliance compensation & 65.8 & 24.9 & 27.8 & 106 & 66.7 & 25.6 & 27.3 & 103 \\
$-$ radius estimate (nominal 32\,mm) & 100.0 & 78.5 & 4.9 & 0 & 97.5 & 68.7 & 9.5 & 3 \\
$-$ compensation, $-$ radius & 71.0 & 28.8 & 25.7 & 100 & 70.1 & 28.6 & 25.3 & 99 \\
single peak sample (no ramp fit) & 100.0 & 85.0 & 3.4 & 0 & 98.6 & 78.2 & 7.1 & 1 \\
$+$ contact-offset estimation & 100.0 & 89.3 & 2.9 & 0 & 100.0 & 89.3 & 3.0 & 0 \\
\bottomrule
\end{tabular}
\end{adjustbox}
\par\vspace{2pt}
{\footnotesize 3-cl./Stage: accuracy (\%); MAPE: modulus error (\%); FP: non-ripe fruit cut.}
\end{table}

\textbf{System components.} Table~\ref{tab:sysabl} collects the effect of removing each simulator component, drawn from the experiments of this section.

\begin{table}[!ht]
\caption{System-level ablation (20 layouts unless stated).}
\label{tab:sysabl}
\centering
\small
\begin{tabular}{@{}p{0.36\linewidth}p{0.58\linewidth}@{}}
\toprule
\textbf{Configuration} & \textbf{Effect}\\
\midrule
Full system & 0 unripe/overripe cuts, 55.6 ripe fruit/h, overlap $\le$0.05\,mm\\
$-$ squeeze test (colour targets cut) & 386/855 cuts not ripe (45.1\%); 44.2 ripe fruit/h; makespan $+$26\%\\
$-$ contact dynamics (kinematic fruit) & fingers penetrate neighbours up to 18.4\,mm in 17--23\% of frames\\
$-$ wrist light (night) & colour accuracy 85.1$\to$59.5\%; touch unchanged (100\%)\\
Colour AND touch fusion & precision 100\%, day recall 78.2\% (vs.\ 100\% touch alone)\\
GelSight-type instead of DIGIT-type gel & 3-class 99.9\%, stage 85.5\% (DIGIT-type: 99.9\%, 85.4\%; Monte Carlo, $n{=}5000$); frame time 2.6 vs.\ 3.1\,ms\\
\bottomrule
\end{tabular}
\end{table}

\subsection{Sensitivity of the Estimator}
\begin{figure}[!ht]
\centering\includegraphics[width=0.85\linewidth]{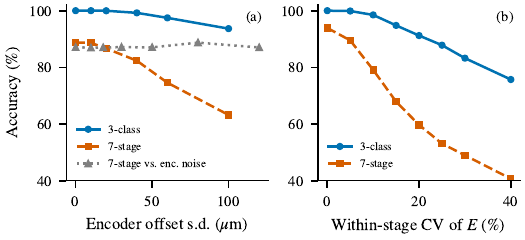}
\caption{Monte-Carlo sensitivity of the squeeze-test grading. (a) Encoder zero offset and random encoder noise. (b) Within-stage biological variability of fruit modulus.}
\label{fig:sens}
\end{figure}

Fig.~\ref{fig:sens}a varies sensor imperfections. Random encoder noise up to 120\,\textmu m barely matters, because the 41-sample fit averages it, and neither does force noise up to 8\% (3-class accuracy $\ge$99.5\%). A per-probe encoder zero offset is the dominant error. It acts like a contact-detection error and biases $\hat E$: at 100\,\textmu m s.d. the exact-stage accuracy drops from 88.7\% to 63.2\% and the class accuracy to 93.7\%. The probe force matters little between 1.6 and 5\,N (MAPE 4.5\% to 2.5\%). Fig.~\ref{fig:sens}b replaces the uniform bands with log-normal firmness around each stage centre. Class accuracy stays above 94.8\% up to a within-stage coefficient of variation of 15\% and falls to 75.7\% at 40\%. Biological variability, not sensing noise, is therefore the main limit to expect on real fruit.

\subsection{Harvest-Level Outcomes}
\begin{figure}[!ht]
\centering\includegraphics[width=0.75\linewidth]{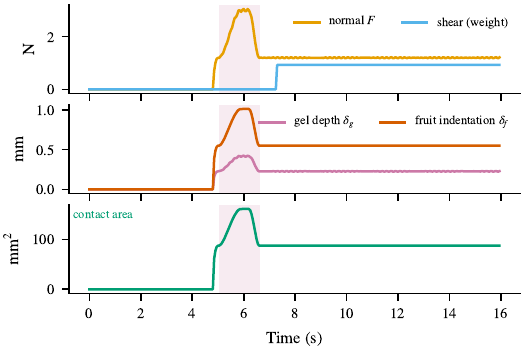}
\caption{Tactile signals during the pick of a pink (S4) tomato. Shaded: squeeze test. Shear from the fruit weight appears after the pedicel is cut.}
\label{fig:signals}
\end{figure}

Table~\ref{tab:harvest} compares complete runs. Without the touch test the robot cuts every target, so 45.1\% of all cuts (386 of 855) were unripe or overripe tomatoes. This cut-all run is a worst-case reference for damage, not a competing vision system; the colour-gated comparison is given in Section~\ref{sec:vision}. With the touch test, no wrong cut occurred (95\% upper bound 1.0\% of non-ripe fruit) and no ripe fruit was missed. The squeeze adds 1.6\,s per fruit. However, rejected fruit is released in place and not transported to the crate, so the makespan fell by 20.8\% and ripe-fruit throughput rose from 44.2 to 55.6 per hour. Compared with a robot that rejects fruit by colour alone, which would also skip transport of rejected fruit, the cost of touch is the squeeze itself: 1.6\,s, or 4.5\% of the 35.5\,s cycle per target. Fig.~\ref{fig:signals} shows the tactile signals during one ripe pick: the squeeze, the hold force while the pedicel is cut, and the shear that appears when the fruit's weight hangs in the fingers.

\begin{table}[!ht]
\caption{Harvest outcomes over 20 layouts (mean $\pm$ s.d. per layout).}
\label{tab:harvest}
\centering
\begin{adjustbox}{max width=\linewidth}
\begin{tabular}{@{}lcc@{}}
\toprule
 & \textbf{Without touch test} & \textbf{With touch test (ours)}\\
\midrule
Ripe tomatoes harvested & 469 / 469 & 469 / 469\\
Unripe tomatoes cut & 295 / 295 & \textbf{0} / 295\\
Overripe tomatoes cut & 91 / 91 & \textbf{0} / 91\\
Makespan per layout (s) & 1904 $\pm$ 381 & \textbf{1507} $\pm$ 302\\
Time per target (s) & 44.8 & \textbf{35.5}\\
Ripe tomatoes per hour & 44.2 & \textbf{55.6}\\
\bottomrule
\end{tabular}
\end{adjustbox}
\end{table}

\subsection{Contact Dynamics}
\begin{figure}[!ht]
\centering\includegraphics[width=0.75\linewidth]{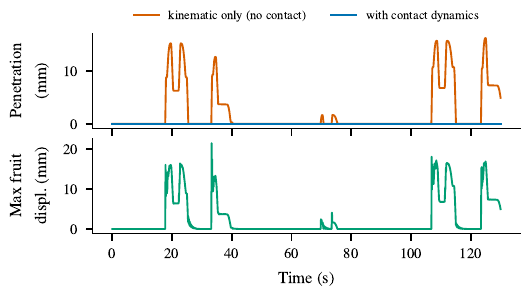}
\caption{First 130\,s of one layout. Top: deepest penetration of a finger into a non-target tomato without and with contact dynamics. Bottom: largest displacement of a pushed tomato.}
\label{fig:phys}
\end{figure}

With kinematic fruit (no contact handling), the fingers passed through neighbouring tomatoes by up to 16.8--18.4\,mm, in 17--23\% of all frames. With the pendulum and position-based contact model, the maximum residual overlap was 0.05\,mm or less, and neighbours were pushed up to 28--44\,mm (median of displaced fruit about 17--19\,mm) before swinging back (Fig.~\ref{fig:phys}). Because fruit and pedicel rotate together about the rachis joint, no fruit visually detaches before it is cut.

\subsection{Runtime}
One tactile frame ($240\times74$ height map, low-pass, shading and markers) takes 3.1\,ms (DIGIT-type) or 2.6\,ms (GelSight-type) per finger on a single CPU thread in a headless browser. That is about 150\,Hz for both fingers, well above the 15\,Hz display rate. The contact solver updates only fruit near the hand or still moving (typically $<$20 bodies) and is negligible next to rendering.

% ===========================================================================
\section{Discussion and Limitations}\label{sec:discussion}
The simulator shows that a squeeze test of under two seconds can make the harvest decision insensitive to lighting and can reject overripe fruit that colour accepts. It also shows that the per-probe zero offset of the finger encoder, together with within-stage variability of fruit firmness, will determine real-world accuracy.

The study has clear limits. The modulus bands are synthetic and well separated between classes, which is why class accuracy saturates at 100\%; real bands overlap, as Fig.~\ref{fig:sens}b quantifies. The contact model is Hertzian and quasi-static; it ignores viscoelasticity, the curvature of the Fin Ray face under load and local skin properties. The optical model is procedural rather than calibrated like Taxim \citep{si2022taxim}. The colour baseline is a simple chromaticity classifier rather than a trained detector. A learned detector would likely recover part of the night-time loss under lamps, but not without the wrist light (4\% luminance), and in our scene overripe fruit share the S6 surface colour, so the overripe errors of colour are partly a modelling choice; real overripe fruit may show weak colour cues. Fruit--plant dynamics use rigid pendulums rather than rods \citep{deng2024gazeboplants}. None of these results has yet been validated on hardware.

% ===========================================================================
\section{Conclusions and Future Work}\label{sec:conclusion}
We presented a tomato-harvesting simulator (AgriBot) in which a Fin Ray gripper with an elongated tactile skin squeeze-tests every fruit before cutting. The fruit modulus is recovered and mapped to USDA stages, and only stages 4--6 are harvested. In simulation the touch test eliminated unripe and overripe cuts, was unaffected by night-time loss of colour and increased ripe-fruit throughput, while contact dynamics kept the hand from passing through neighbouring fruit.

Future work will (i)~build the tactile Fin Ray finger on our TPU gripper \citep{bhourji2026picking}, (ii)~calibrate gel optics and stage bands against penetrometer and compression tests on greenhouse tomatoes \citep{kader1978firmness}, (iii)~adopt contact-offset estimation in the on-board estimator and learn the stage directly from tactile images, and (iv)~run the same cases on the real Husky--Franka platform in a greenhouse.

\section*{Acknowledgments}
The authors thank MBZUAI, the University of Windsor and the Thapar Institute of Engineering and Technology for supporting this work.
% If the simulator user interface builds on a third-party web template, credit it here.

\section*{CRediT authorship contribution statement}
\textbf{Rajmeet Singh:}
Conceptualization,
Methodology,
Software,
Investigation,
Visualization,
Writing -- original draft.
\textbf{Manveen Kaur:} Investigation,
Visualization. 
\textbf{Appaso Gadade:} Methodology, Writing -- original draft.
\textbf{Shahpour Alirezaee:} Methodology, Supervision.

\section*{Funding}
This research received no specific grant from any funding agency.

\section*{Declaration of competing interest}
The authors declare that they have no known competing financial interests or personal relationships that could have appeared to influence the work reported in this paper.

\section*{Data availability}
The simulator, experiment scripts and the raw data behind every figure and table (seeds, per-fruit estimates) will be released in a public repository upon publication; the repository link will be added at proof stage.

\bibliography{references}

\end{document}